\pdfoutput=1
\PassOptionsToPackage{table}{xcolor}
\documentclass{style}
\usepackage[T1]{fontenc}
\usepackage{amsmath,amssymb}
\usepackage{graphicx}
\usepackage{booktabs}
\usepackage{multirow}
\usepackage{array}
\usepackage{adjustbox}
\usepackage{makecell}
\usepackage{listings}
\usepackage{enumitem}
\usepackage{needspace}
\usepackage{microtype}
\usepackage[scaled=0.92]{zi4}

\makeatletter
\renewcommand{\BreakableUnderscore}{\leavevmode\prw@zbreak\textunderscore\discretionary{}{}{}\prw@zbreak}
\makeatother
\definecolor{codec}{HTML}{8C0000}
\definecolor{codeink}{HTML}{8C0000}
\definecolor{toolink}{HTML}{596675}
\colorlet{gaintint}{codec!7}
\newcommand{\gain}[1]{\cellcolor{gaintint}#1}

\newcommand{\tbf}[1]{{\fontseries{bx}\selectfont #1}}

\definecolor{codebg}{HTML}{F8F7F4}
\definecolor{coderule}{HTML}{DDDAD0}
\definecolor{codestr}{HTML}{2F6B3F}
\lstdefinestyle{py}{
  language=Python, basicstyle=\ttfamily\scriptsize, upquote=true,
  keywordstyle=\bfseries, stringstyle=\color{codestr},
  commentstyle=\color{codec}\bfseries, showstringspaces=false,
  columns=fullflexible, keepspaces=true, breaklines=true,
  backgroundcolor=\color{codebg}, frame=single, rulecolor=\color{coderule},
  framesep=4pt, xleftmargin=4pt, xrightmargin=4pt, aboveskip=4pt, belowskip=2pt,
  emph={robo}, emphstyle=\color{codeink}\bfseries, numbers=none}
\setlist{leftmargin=*,itemsep=2pt,topsep=3pt,parsep=0pt}

\title{\hyphenpenalty=10000\exhyphenpenalty=10000 PyRUA-Coder~1.0: Towards a Real-Time Open-World Robot-Use Agent\par}

\renewcommand{\authorfont}{\fontsize{12}{14}\selectfont}
\makeatletter
\renewcommand\author[2][]{\addtolist[#1]{#2}{\authorlist}{\authorformat}{\hspace{0.8em}}}
\renewcommand\affiliation[2][]{\addtolist[#1]{#2}{\affiliationlist}{\affiliationformat}{\qquad}}
\makeatother
\author[1*]{Ruiyang~Si}
\author[1*]{Guodong~Lv}
\author[1*]{Jiayu~Huang}
\author[1]{Haoqing~Wang}
\author[1]{Xiaoyi~Zhang}
\author[1]{Kewei~Zhang}
\author[1]{Feixiang~Ruan}
\author[1]{Yintianrun~Zhang}
\author[1]{Yufan~Deng}
\author[1]{Yichen~Liu}
\author[1]{Xu~Huang}
\author[1]{Ye~Huang}
\author[1]{Yihao~Zhang}
\author[1]{Hao~Chen}
\author[1]{Shukai~Gong}
\author[2]{Duomin~Wang}
\author[3]{Haiwen~Feng}
\author[3]{Xiuyu~Li}
\author[2]{Zhen~Dong}
\author[1\dagger]{Daquan~Zhou}
\affiliation[1]{DAGroup, Peking University}
\affiliation[2]{NVIDIA}
\affiliation[3]{Magenta Labs, Impossible Inc.}
\contribution[*]{Equal Contribution}
\contribution[\dagger]{Corresponding Author}

\checkdata[
\raisebox{-0.2em}{\includegraphics[width=0.025\linewidth]{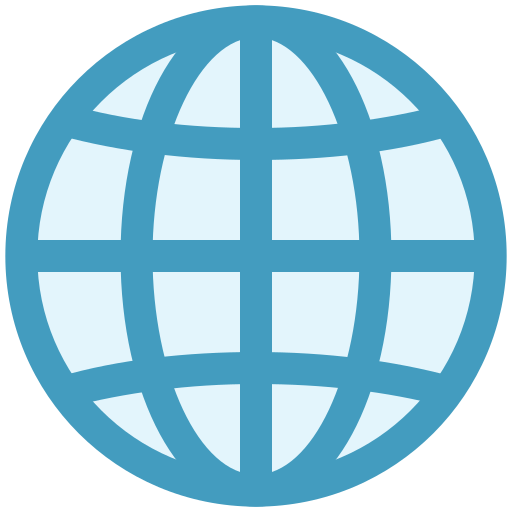}}~~Project Page]{\href{https://dagroup-pku.github.io/PyRUA-Lean/coder/}{\texttt{https://dagroup-pku.github.io/PyRUA-Lean/coder/}}
\\[-1.5ex]}

\checkdata[
\raisebox{-0.2em}{\includegraphics[width=0.025\linewidth]{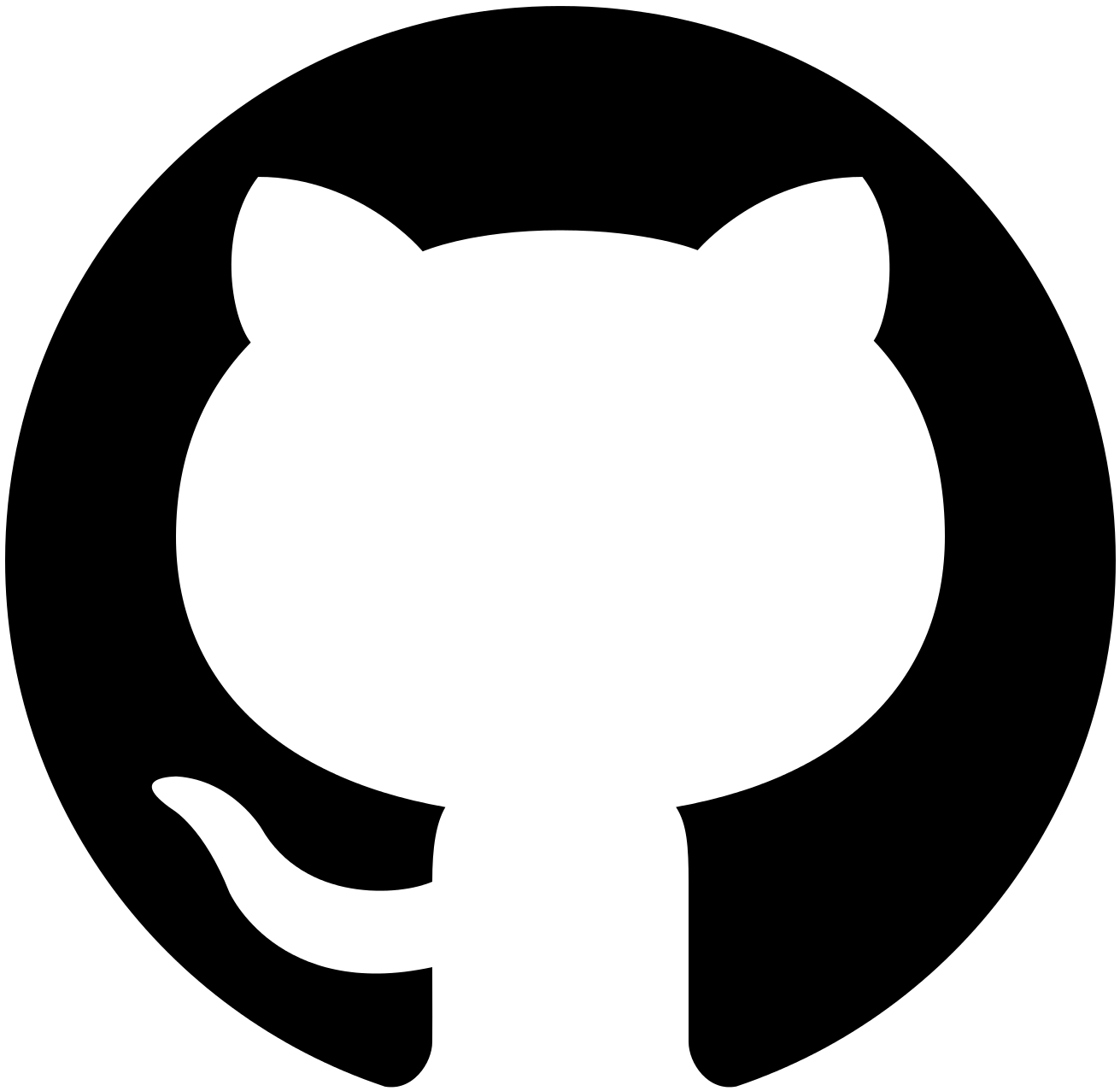}}~~GitHub Repo]{\href{https://github.com/DAGroup-PKU/PyRUA-Lean/tree/Coder}{\texttt{https://github.com/DAGroup-PKU/PyRUA-Lean/tree/Coder}}
\\[-1.7ex]}

\checkdata[
\raisebox{-0.2em}{\includegraphics[width=0.025\linewidth]{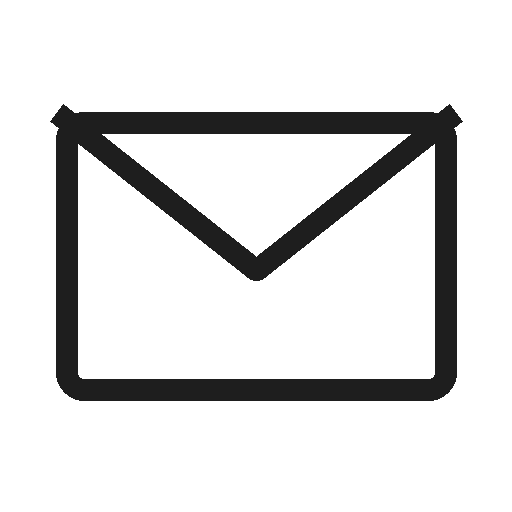}}~~Corresponding Author]{\href{mailto:zhoudaquan21@gmail.com}{\texttt{Daquan Zhou}}
\\[-1.7ex]}

\abstract{
Robot-use agents must reconcile two seemingly competing objectives: 
real-time execution and open-world generalization. We observe that 
the need for explicit reasoning is intrinsically tied to text-based action 
representation. Things become different when it comes to code-based action representation. While conventional end-effector (EEF) actions encode 
isolated motions, executable code inherently captures spatial 
relationships, temporal dependencies, and compositional logic, 
making much of the explicit chain-of-thought redundant. This motivates 
\textbf{Residual Contextual Reasoning (RCR)}, which replaces standalone 
reasoning with line-level semantic annotations that preserve 
task-relevant context beyond what executable code expresses. By 
unifying direct EEF control and high-level function calls with 
residual contextual semantics, code becomes a shared representation 
for action, reasoning, and memory. Building on this principle, we 
introduce \textbf{PyRUA-Coder~1.0}, an open 27B robot-use agent trained 
exclusively in simulation through Residual Context Distillation and 
reinforcement learning. Across five simulation benchmarks, 
PyRUA-Coder outperforms an equally sized reasoning agent with 
18--45$\times$ lower token consumption and achieves approximately 
1\,s per inference turn. RCR further improves zero-shot task success 
over code-only generation by 6.6 and 12.1 percentage points on two 
unseen benchmarks. On RoboTwin~2.0, involving an unseen robot and 
physics engine, PyRUA-Coder achieves 57.1\% success, 3.8$\times$ that 
of the strongest evaluated vision-language-action or world action 
model. The same policy operates zero-shot and in real time on an 
unseen physical dual-arm robot. These results suggest 
that effective open-world robot use requires not more explicit 
reasoning, but a more expressive action representation complemented 
by task-relevant residual context.
}

\begin{document}
\maketitle

\suppressfloats[t]
\begin{figure}[t!]
  \centering
  \includegraphics[width=\linewidth]{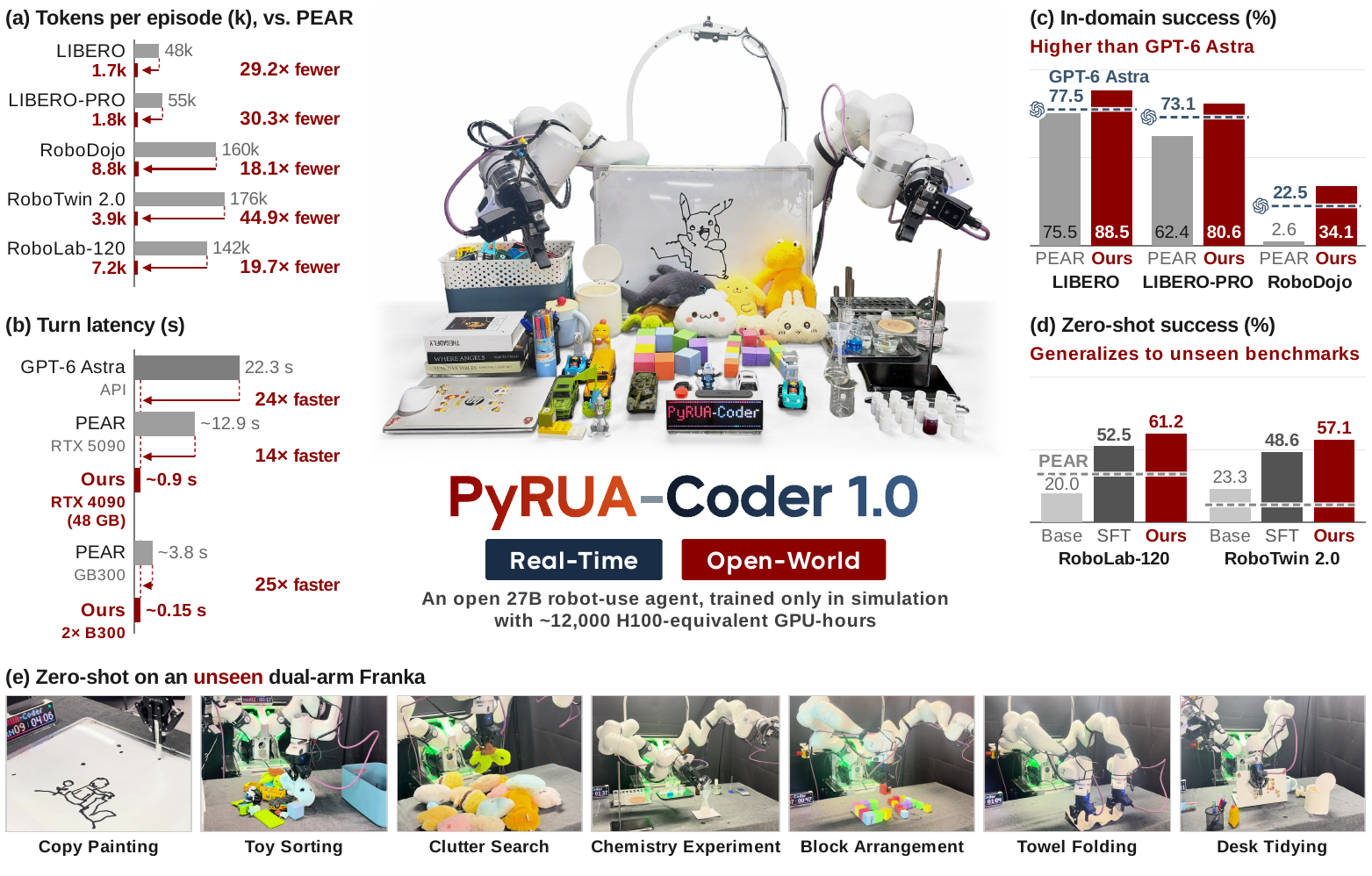}
  \caption{\textbf{PyRUA-Coder~1.0 at a glance.} An open 27B agent post-trained only in simulation runs zero-shot, in real time, on an unseen dual-arm Franka Research~3 (center).
    \emph{(a)} Generated tokens per episode, reasoning included, against PEAR.
    \emph{(b)} Seconds per LIBERO turn; GPT-6 Astra is measured via its API.
    \emph{(c)} In-domain success against GPT-6 Astra controlling the end effector directly (EEF as Action), at maximum effort with PEAR's protocol (RoboDojo: the public leaderboard at medium effort, on another episode set).
    \emph{(d)} Zero-shot success on two unseen benchmarks: base model, SFT and RL (ours), against PEAR.
    \emph{(e)}~Real-world runs in seven task families.}
  \label{fig:teaser}
\end{figure}

\section{Introduction}
\label{sec:intro}

Open-world manipulation requires following novel instructions in unfamiliar scenes, often on unfamiliar robots.
Vision-language-action (VLA) models learn low-level control from large teleoperated datasets~\cite{brohan2023rt2,kim2024openvla,black2025pi0,intelligence2025pi05}, yet their performance degrades sharply when goals or layouts change~\cite{zhou2025liberopro}.
An emerging alternative is the robot-use agent: a vision-language model (VLM) observes camera feeds and acts through an end-effector (EEF) interface, analogous to how a computer-use agent operates a desktop~\cite{si2026pyrualean,tang2026pear,fan2026captain,yuan2026unirobotagent}.
Because these agents build on pre-trained VLMs, they bring broad, generalizable visual and semantic knowledge to each task and can be post-trained in simulation rather than on teleoperated demonstrations~\cite{tang2026pear,fan2026captain,liu2026agenticroborl}.

Yet real-time execution and open-world generalization appear to be at odds, because generalization has so far relied on explicit reasoning.
EEF-as-Action agents such as PEAR~\cite{tang2026pear} emit one end-effector target per turn, each preceded by a chain of thought of about three thousand tokens, so routine manipulation becomes many slow turns.
GPT-6 Astra~\cite{openai2026astra} reaches high success on LIBERO in the same way at maximum reasoning effort, but takes 22.3\,s per turn through its API.

We observe that the need for explicit reasoning is intrinsically tied to the action representation.
Consider asking a robot to lift a block: the arm moves above the object, descends, closes its gripper, and lifts.
An end-effector action encodes each such motion in isolation, so the agent must reason in natural language about where to move, in what order, and how to verify each step.
Executable code inherently captures these relations: spatial relationships as coordinates computed from perception, temporal dependencies as the order of its lines, and compositional logic as branches and loops over measured results.
Code thus holds the mathematics, semantics, and reasoning of a task in one executable representation, which suits robot-use agents and makes much of the explicit chain of thought redundant.
Code as Action is a higher-level abstraction that subsumes EEF as Action: a Code-as-Action agent writes the whole lift as one short Python cell over the same end-effector commands, while a cell holding a single \texttt{robo.move\_to} is exactly one EEF-as-Action step.

\begin{figure}[t!]
  \centering
  \includegraphics[width=\linewidth]{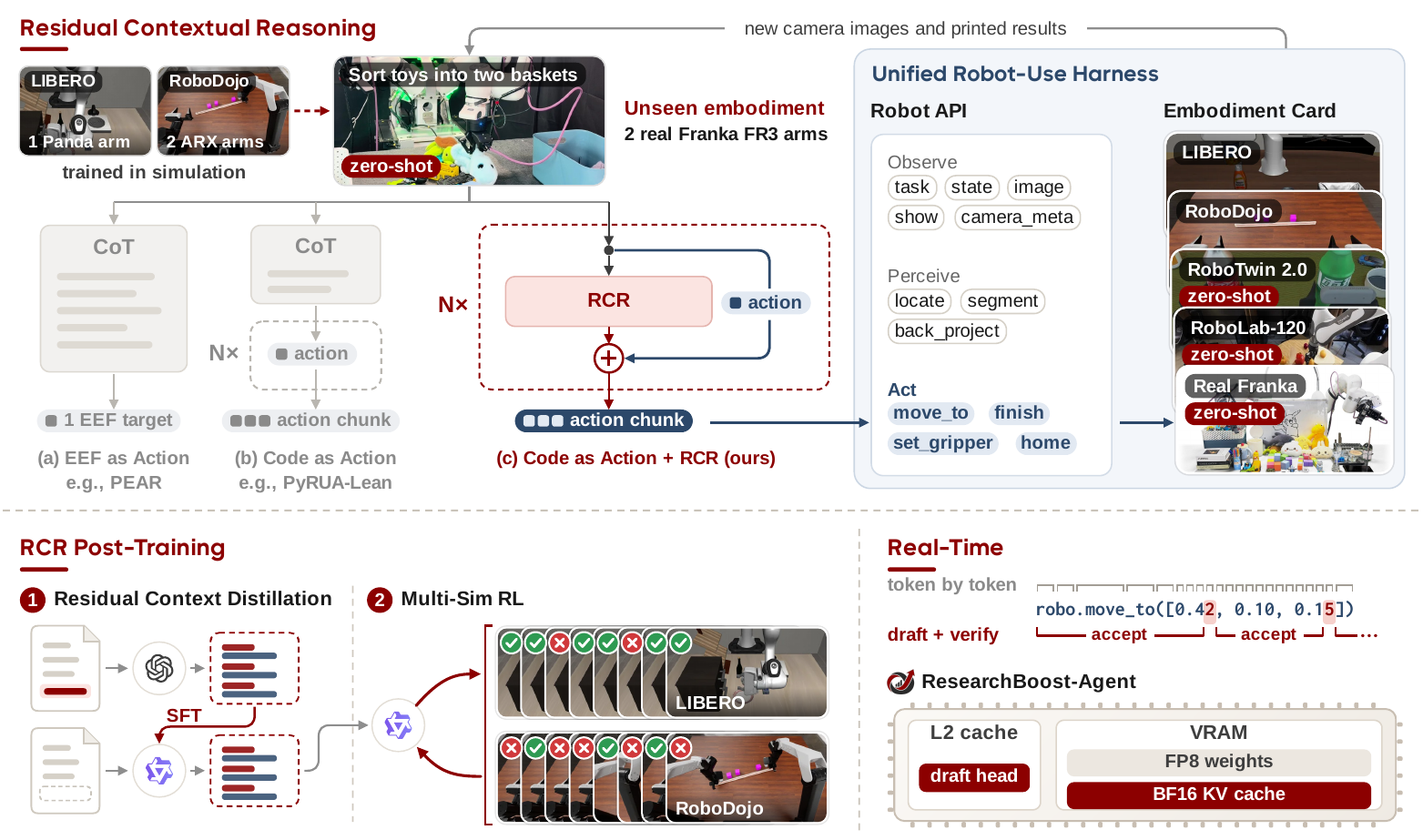}
  \caption{\textbf{Training and inference of PyRUA-Coder~1.0.}
    \emph{Top:} three ways to act in one call, and zero-shot transfer from simulation to an unseen dual-arm Franka. \emph{(a)} EEF as Action: a chain of thought (CoT), then one end-effector target. \emph{(b)} Code as Action: a CoT, then $N$ actions as one action chunk. \emph{(c)} Ours: Residual Contextual Reasoning (RCR) within the code replaces the CoT; the chunk runs through one Robot API and one Embodiment Card per embodiment.
    \emph{Bottom left:} Residual Context Distillation, then Multi-Sim RL.
    \emph{Bottom right:} MTP drafting with Block Verification (red: draft misses), and the GPU layout ResearchBoost-Agent kept.}
  \label{fig:method}
\end{figure}

This view distinguishes three ways to act (Figure~\ref{fig:method}).
\emph{(a)}~An EEF-as-Action agent reasons about every waypoint from scratch and then emits one end-effector target.
\emph{(b)}~A Code-as-Action agent chains several actions into one call but typically still writes a standalone chain of thought first, which its code then largely restates.
\emph{(c)}~We replace this standalone reasoning with \emph{Residual Contextual Reasoning} (RCR): line-level semantic annotations that preserve the task-relevant context beyond what the executable code expresses.
Unifying direct end-effector control and high-level function calls with this residual context makes code a shared representation for action, reasoning, and memory, as variables persist across cells in one Python session and earlier cells stay in context.
As in residual learning~\cite{he2016resnet}, this residual is far easier to produce than the full reasoning, yet it remains essential: a policy that writes code alone falls into repetition loops on unseen robots.

Prior work such as PyRUA-Lean~\cite{si2026pyrualean} showed that frontier coding models reach strong accuracy at low token cost with Code as Action, but relied mainly on proprietary cloud APIs and trained its compact open coder on a single benchmark.
We present \textbf{PyRUA-Coder~1.0}, an open 27B Code-as-Action robot-use agent with RCR, post-trained entirely in simulation for real-time zero-shot deployment (Figure~\ref{fig:teaser}).
It operates in a unified robot-use harness spanning four simulation suites and an unseen physical dual-arm Franka Research~3, sharing one system prompt and one twelve-function Robot API across all platforms while swapping only a short Embodiment Card per robot.
The Robot API pairs Cartesian end-effector pose and gripper commands, at the same level as an EEF-as-Action interface, with high-level function calls for perception, and has no frozen VLAs or scripted skills underneath, so the higher-level abstraction comes from the program alone.

We post-train Qwen3.8-27B~\cite{qwen2026qwen38} in only two simulators, LIBERO~\cite{liu2023libero} and RoboDojo~\cite{chen2026robodojo}, keeping the vision encoder frozen throughout so visual representations do not overfit to synthetic renderings.
In Stage~1, \emph{Residual Context Distillation}, we perform supervised fine-tuning (SFT) on balanced successful trajectories from GPT-6 Astra in both simulators, distilling RCR from the teacher's context into a student that then writes it on its own with extended thinking disabled.
In Stage~2, we run online reinforcement learning (RL) with Group Relative Policy Optimization (GRPO)~\cite{shao2024deepseekmath} and Score Centering~\cite{marek2026scorecentering} under a sparse binary task-success reward that mirrors real-world deployment where no dense simulator oracle exists.

Short, structured Python also suits real-time local serving: unlike free-form prose, robot code follows regular syntax and recurring API patterns, so it is easy to draft via speculative decoding, and a turn takes about 1\,s on a single 48\,GB RTX~4090 GPU alongside perception, fast enough for closed-loop control of a real robot.
Across five simulation benchmarks spanning three physics engines and four embodiments, PyRUA-Coder~1.0 outperforms PEAR on every benchmark with 18--45$\times$ fewer tokens and transfers zero-shot to unseen grippers, robots and physics engines; on RoboTwin~2.0 it reaches 57.1\%, 3.8$\times$ the strongest evaluated VLA or world action model. It also runs zero-shot on an unseen physical dual-arm Franka Research~3 in seven real-world task families, including whiteboard sketching, semantic toy sorting, image-guided clutter search, glassware manipulation, goal-conditioned block arrangement, bimanual towel folding, and multi-step desk tidying, without real-robot training data (Figure~\ref{fig:teaser}).
Together, these results suggest that open-world robot use needs not more explicit reasoning but a more expressive action representation complemented by residual context.

The main contributions of this work are as follows:
\begin{enumerate}[label=\arabic*., leftmargin=1.8em, labelsep=0.5em, itemsep=3pt, topsep=3pt, parsep=0pt, before=\setlength{\emergencystretch}{2em}]
  \item \textbf{A unified robot-use harness and action space.} We unify four simulation suites and a physical dual-arm Franka Research~3 under one shared system prompt, one low-level Robot API of twelve Python functions, and a swappable Embodiment Card, so moving to a new robot changes only that card. Casting end-effector control as executable Python makes EEF as Action a special case of Code as Action, which also captures spatial relationships, temporal dependencies, and compositional logic. A perception ablation shows how spatial-grounding needs shift from compact open backbones to frontier VLMs.
  \item \textbf{Residual Contextual Reasoning learned in simulation.} With extended thinking disabled, the policy replaces the standalone chain of thought with RCR, line-level semantic annotations that carry only the task-relevant context its code does not express. We post-train Qwen3.8-27B purely in simulation with Residual Context Distillation, a form of context distillation, followed by binary-reward RL with GRPO and Score Centering. Against code alone, RCR suppresses repetition loops and improves zero-shot success by 6.6 and 12.1 points on two unseen benchmarks; against EEF as Action, it costs an order of magnitude fewer tokens.
  \item \textbf{Real-time zero-shot robot use in the open world.} A robot-code MTP draft head and equivalence-verified FP8 serving reach $\sim$1\,s per turn on a single 48\,GB RTX~4090 GPU, 14$\times$ faster than PEAR. Trained only in simulation, the policy transfers zero-shot to unseen tasks, robots and physics engines (61.2\% on RoboLab-120, 57.1\% on RoboTwin~2.0) and to an unseen physical dual-arm Franka Research~3 in seven real-world task families, succeeding in 7/10 goal-image stacking and 8/10 clutter-search trials.
\end{enumerate}

\needspace{7\baselineskip}
\section{Unified Robot-Use Harness}
\label{sec:harness}
\suppressfloats[t]

\begin{table}[t]   %
  \centering
  \caption{\textbf{Unified action.} Motion commands (\texttt{move\_to}, \texttt{set\_gripper}, \texttt{home}) executed per model call. An EEF-as-Action agent executes exactly one in every call. PyRUA-Coder~1.0 chooses per code cell: none (look or verify), one, or an action chunk of more than one; the last row averages the five benchmarks.}
  \label{tab:unified-action}
  \scriptsize
  \setlength{\tabcolsep}{9pt}
  \begin{tabular}{@{}lccc@{\hspace{18pt}}c@{}}
    \toprule
    & \multicolumn{3}{c}{\tbf{Share of Calls (\%)}} & \\
    \cmidrule(lr){2-4}
    \tbf{Motion Commands per Call} & ${=}\,0$ & ${=}\,1$ & ${>}\,1$ & \tbf{Mean} \\
    \midrule
    \tbf{EEF as Action} & 0.0 & \tbf{100.0} & 0.0 & \tbf{1.00} \\
    \midrule
    \multicolumn{5}{@{}l}{\tbf{PyRUA-Coder~1.0} (Code as Action)} \\
    \quad LIBERO       & 19.8 & 52.6 & 27.6 & 1.14 \\
    \quad LIBERO-PRO   & 20.6 & 52.9 & 26.5 & 1.12 \\
    \quad RoboDojo     & 18.7 & 36.6 & 44.7 & 2.56 \\
    \quad RoboTwin~2.0 & 20.6 & 56.3 & 23.0 & 1.14 \\
    \quad RoboLab-120  & 22.5 & 47.9 & 29.6 & 1.20 \\
    \cmidrule{1-5}
    \quad \tbf{Average} & \tbf{20.4} & \tbf{49.3} & \tbf{30.3} & \tbf{1.43} \\
    \bottomrule
  \end{tabular}
\end{table}

\subsection{Unified Embodiments}
\label{sec:harness-embodiments}

Building on PyRUA-Lean~\cite{si2026pyrualean}, we bring four simulators (LIBERO~\cite{liu2023libero}, RoboDojo~\cite{chen2026robodojo}, RoboTwin~2.0~\cite{chen2025robotwin2}, and RoboLab-120~\cite{yang2026robolab}) and an unseen physical dual-arm Franka Research~3 under one shared system prompt and one Robot API.
Unlike benchmark-specific coding harnesses, our prompt has no task- or benchmark-specific knowledge sections; it is a single shared template, and the policy ends each episode explicitly with \texttt{finish("success" | "failure")}.
All platform-specific geometry (arm names, base poses, gripper bounds, camera parameters, and step budgets) lives in a short Embodiment Card that is swapped per station.
The Robot API's twelve functions fall into observation (\texttt{robo.task}, \texttt{robo.state}, \texttt{robo.image}, \texttt{robo.show}, \texttt{robo.camera\_meta}), perception (\texttt{robo.locate}, \texttt{robo.segment}, \texttt{robo.back\_project}), and actuation or termination (\texttt{robo.move\_to}, \texttt{robo.set\_gripper}, \texttt{robo.home}, \texttt{finish}).
Actuation calls return results that the next line can test, such as \texttt{m.reached} after a move or \texttt{g.holding} after a grasp.

\subsection{Unified Action: EEF as Action and Code as Action}
\label{sec:harness-action}

EEF-as-Action agents such as PEAR~\cite{tang2026pear} output one change of each end effector's pose and gripper width per turn, and inverse kinematics turns it into joint commands.
Our harness acts at the same level: \texttt{robo.move\_to} takes a Cartesian end-effector target in a canonical table frame, \texttt{robo.set\_gripper} sets the parallel-jaw opening, and \texttt{robo.home} returns the arm, with no frozen VLA policy or scripted task skill underneath.
Because a pose target is an ordinary function call, a cell that holds a single \texttt{robo.move\_to} is exactly one EEF-as-Action step.
Code as Action therefore subsumes EEF as Action, unifies direct end-effector control with high-level function calls, and adds what a single-pose interface cannot express: spatial relationships, computed as exact 3D geometry from perception calls and standard Python libraries such as NumPy and OpenCV (for example, ray-plane intersection, or stroke extraction in real-world Copy Painting); temporal dependencies, by chaining several targets into an action chunk; and compositional logic, by guarding transitions with branching checks and loops, while requesting a camera view only when contact or alignment needs one.
Because every cell runs in one persistent Python session and earlier cells stay in the model's context, variables such as measured positions, along with helper functions and imports, stay available across turns, making code a shared representation for action, reasoning, and memory.
On unseen RoboLab-120, for example, one cell carries a cube over a bin, lowers it, opens the gripper and withdraws, four EEF-as-Action steps in a single call.
An EEF-as-Action agent instead reasons at length before every waypoint, so a multi-step manipulation takes many turns and builds up a large visual context.

PyRUA-Coder~1.0 picks the granularity on every call.
Averaged over the five benchmarks, 49.3\% of its code cells execute exactly one motion command (\texttt{move\_to}, \texttt{set\_gripper} or \texttt{home}), the step an EEF-as-Action agent takes; 30.3\% chain two or more; and 20.4\% only look or verify (Table~\ref{tab:unified-action}).
On average a cell executes 1.43 motion commands, where an EEF-as-Action agent executes exactly one per call.
The mix follows the task: the bimanual tasks of RoboDojo get the most chunks (45\%, and 5\% of their cells chain seven or more actions), and RoboTwin~2.0 the most single steps (56\%).
RoboDojo also has the highest mean, 2.56 motion commands per cell against 1.12--1.20 on the other benchmarks, largely from loops that repeat a gripper or pose command to let time pass while an opponent plays tic-tac-toe, a demonstrator sorts objects, or a conveyor carries them, all within a single cell.
Writing code thus keeps the step-by-step control of EEF as Action and adds chunks where the task allows them.

\subsection{Weaker Models Need Stronger Harnesses}
\label{sec:harness-ablation}

\begin{figure}[t!]
  \centering
  \includegraphics[width=\linewidth]{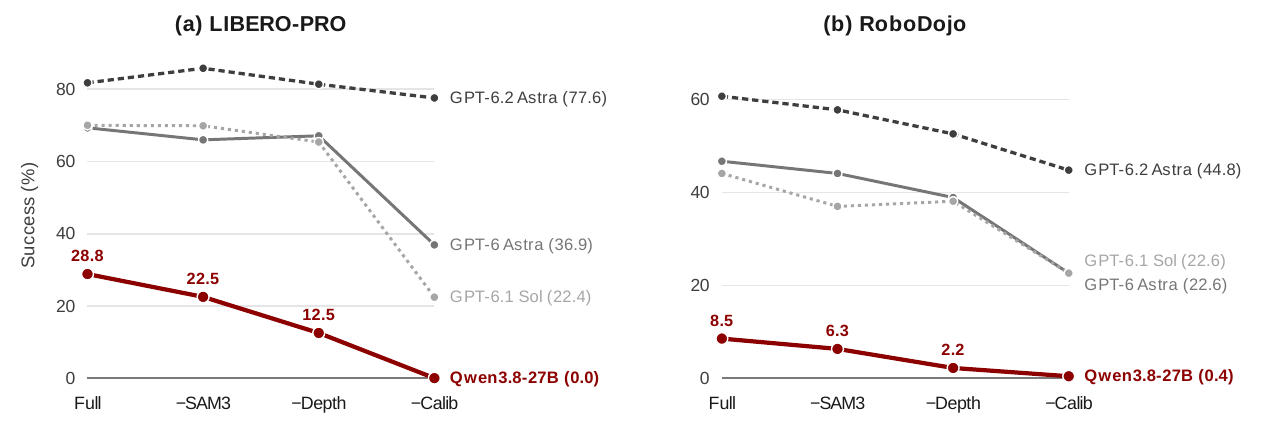}
  \caption{\textbf{Perception stack ablation across model scales.} Success rate (\%) as segmentation ($-$SAM3), metric depth ($-$Depth, calibration kept), and camera calibration ($-$Calib, RGB only) are removed in turn on LIBERO-PRO (left) and 54-task RoboDojo (right), with GPT models at \texttt{high} effort and Qwen3.8-27B at \texttt{xhigh}. Qwen3.8-27B fails without calibration, whereas GPT-6.2 Astra degrades gently.}
  \label{fig:perception}
\end{figure}

We ask how much perception a robot-use harness should provide, and how much 3D grounding it can leave to the VLM.
To see how the answer changes with model capability, we remove our perception stack one layer at a time. Starting from the full harness (\emph{Full}), we disable open-vocabulary segmentation (\emph{$-$SAM3}), then remove metric depth back-projection but keep the camera matrices (\emph{$-$Depth}), and finally remove camera calibration so that only raw RGB remains (\emph{$-$Calib}).
We run this study with four models on single-arm tasks in counterfactual LIBERO-PRO~\cite{zhou2025liberopro} and dual-arm tasks in RoboDojo~\cite{chen2026robodojo} (Figure~\ref{fig:perception} and Table~\ref{tab:perception}).
The three frontier GPT models run at \texttt{high} reasoning effort across all four perception levels; base Qwen3.8-27B runs in extended reasoning (\texttt{xhigh}) mode so that it has accuracy to lose, whereas \Cref{sec:posttraining,sec:experiments} compare Base and PyRUA-Coder~1.0 under the same direct code decoding.
Raising GPT-6 Astra from \texttt{high} to \texttt{max} reasoning effort in the full harness lifts LIBERO-PRO from 69.3\% (1.9k tokens/episode) to 79.1\% (5.1k tokens/episode), above the 73.1\% (21.2k tokens/episode) it reaches at \texttt{max} effort under PEAR's direct EEF-as-Action protocol (\Cref{sec:post-rl}), and RoboDojo from 46.7\% to 53.0\%.

The results fall into three regimes.
First, the compact open backbone relies on every perception layer. Qwen3.8-27B drops with each removed component on both benchmarks: on RoboDojo down to near zero, and on LIBERO-PRO from 28.8\% to 22.5\% without segmentation and to 12.5\% without depth, reaching 0.0\% once calibration is removed.
Second, the mid-frontier models (GPT-6 Astra and GPT-6.1 Sol) cope fairly well without segmentation and depth on single-arm tasks, but fall steeply once camera geometry is removed; on dual-arm 3D alignment they already lose 6--8 points once segmentation and depth are both gone.
Third, the strongest frontier model (GPT-6.2 Astra) handles far more of the geometry itself. With uncalibrated RGB alone it reaches 77.6\% on LIBERO-PRO, and its RGB-only 44.8\% on RoboDojo already matches GPT-6.1 Sol with the full harness; segmentation and depth still help on precise bimanual placement.

\emph{Weaker models need stronger harnesses, while stronger models cope better with fewer perception layers.}
PyRUA-Coder~1.0 builds on a compact 27B open model that must run locally in real time, so we keep SAM~3 segmentation, metric depth, and camera calibration, which together provide the spatial grounding it needs.

\begin{table}[t!]
  \centering
  \caption{\textbf{Perception stack ablation across model scales.} Success rate (\%) and total drop $\Delta$ (Full $\to$ $-$Calib, in percentage points) as perception layers are removed. GPT models run at \texttt{high} effort; at \texttt{max} effort in the full harness, GPT-6 Astra reaches 79.1\% on LIBERO-PRO and 53.0\% on RoboDojo.}
  \label{tab:perception}
  \scriptsize
  \setlength{\tabcolsep}{4.2pt}
  \begin{adjustbox}{max width=\linewidth}
  \begin{tabular}{@{}lccccc|ccccc@{}}
    \toprule
    & \multicolumn{5}{c|}{\tbf{LIBERO-PRO}} & \multicolumn{5}{c}{\tbf{RoboDojo}} \\
    \cmidrule(lr){2-6} \cmidrule(l){7-11}
    \tbf{Model} & Full & $-$SAM3 & $-$Depth & $-$Calib & $\Delta$ & Full & $-$SAM3 & $-$Depth & $-$Calib & $\Delta$ \\
    \midrule
    Qwen3.8-27B (\texttt{xhigh}) & 28.8\% & 22.5\% & 12.5\% & \gain{\tbf{0.0\%}} & $-$28.8 & 8.5\% & 6.3\% & 2.2\% & \gain{\tbf{0.4\%}} & $-$8.1 \\
    GPT-6 Astra (\texttt{high}) & 69.3\% & 66.0\% & 67.1\% & 36.9\% & $-$32.4 & 46.7\% & 44.1\% & 38.9\% & 22.6\% & $-$24.1 \\
    GPT-6.1 Sol (\texttt{high}) & 70.0\% & 69.9\% & 65.4\% & 22.4\% & $-$47.6 & 44.1\% & 37.0\% & 38.1\% & 22.6\% & $-$21.5 \\
    GPT-6.2 Astra (\texttt{high}) & \tbf{81.8\%} & \tbf{85.8\%} & \tbf{81.4\%} & \tbf{77.6\%} & $-$4.2 & \tbf{60.7\%} & \tbf{57.8\%} & \tbf{52.6\%} & \tbf{44.8\%} & $-$15.9 \\
    \bottomrule
  \end{tabular}
  \end{adjustbox}
\end{table}

\section{RCR Post-Training}
\label{sec:posttraining}

With direct code generation in our unified robot-use harness, the untrained Qwen3.8-27B~\cite{qwen2026qwen38} base model succeeds in only 3.0\% of episodes on LIBERO and 2.6\% on RoboDojo; it cannot reliably ground 3D coordinates across multi-step Robot API calls or terminate episodes.
We post-train it in simulation only.
Because executable code already captures spatial relationships, temporal dependencies, and compositional logic, the policy does not need a standalone chain of thought; it only needs \emph{Residual Contextual Reasoning} (RCR), the task-relevant context its code does not express (\Cref{sec:residual}).
Residual Context Distillation from GPT-6 Astra teaches it RCR, together with compact single-arm and bimanual code-control priors (\Cref{sec:post-sft}), and online reinforcement learning (RL) then optimizes end-to-end task completion (\Cref{sec:post-rl}).
In both stages, we keep the pre-trained vision encoder frozen so that its visual features do not overfit to synthetic renderings. Training took about 12,000 H100-equivalent GPU-hours.

\subsection{Residual Contextual Reasoning}
\label{sec:residual}

An end-effector action encodes an isolated motion, so an EEF-as-Action agent reasons about every waypoint from scratch. Before each end-effector target, PEAR~\cite{tang2026pear} writes about three thousand tokens of prose that work out where to move, in what order and how to verify each step, and only then emits that target (Figure~\ref{fig:method}\emph{(a)}).
The cost compounds over a task: about two-thirds of PEAR's episodes on RoboDojo and RoboTwin~2.0 exhaust a 256k-token budget before they finish (\Cref{sec:exp-main}).

Executable code captures most of this reasoning itself: spatial relationships become coordinates computed from perception, temporal dependencies the order of its lines, and compositional logic the branches and loops over measured results.
A Code-as-Action agent built on a reasoning model still writes a chain of thought before each cell, now followed by $N$ actions in one action chunk (Figure~\ref{fig:method}\emph{(b)}), so much of what it thinks is then expressed again by its code.

RCR keeps only what the code leaves out. In place of the chain of thought, the policy writes line-level semantic annotations within its code that preserve the task-relevant context the executable statements do not express (Figure~\ref{fig:method}\emph{(c)}).
The whole cell, written in a single model call, is one action chunk, and the policy's reasoning becomes the code together with its annotations.

The name follows residual learning~\cite{he2016resnet}: the policy reasons with reference to its own code rather than from scratch, so the residual is short. A turn of PyRUA-Coder~1.0 takes fewer than 200 generated tokens on average, against several thousand for an EEF-as-Action turn.
Because the cells run in one persistent Python session and remain in the policy's context, code also serves as memory: later cells reuse earlier measurements and variables, and the annotations keep the context of earlier actions in view.
Code alone is not enough for open-world generalization: trained on the same data without RCR, the policy matches in-domain accuracy but on unseen benchmarks repeats failing cells and declares success too early (\Cref{sec:exp-comments}).

\subsection{Stage 1: Residual Context Distillation}
\label{sec:post-sft}

Starting from Qwen3.8-27B, we collect a balanced cold-start corpus of 2,048 successful trajectories split evenly between LIBERO and RoboDojo.
We choose GPT-6 Astra as the distillation teacher. OpenAI reports it as its strongest model for software engineering and computer use~\cite{openai2026astra}, and in our harness it combines perception queries, NumPy coordinate math, reachability guards, and multi-waypoint action chunks in short Python cells with few tokens~\cite{si2026pyrualean}.

The main design choice in Stage~1 is how to distill RCR without long chains of thought.
We address it with \emph{Residual Context Distillation}, a form of context distillation~\cite{askell2021general,snell2022distilling}, which trains a model to behave without a prompt as it does with it: the teacher writes its cells under guidance that appears only in its own context, and the student, fine-tuned on these cells without that guidance, learns to produce RCR on its own with extended thinking disabled.
As \Cref{sec:exp-comments} shows, RCR changes little in domain but adds 6.6 and 12.1 points on the two unseen benchmarks.

\begin{figure}[t!]
  \centering
  \includegraphics[width=\linewidth]{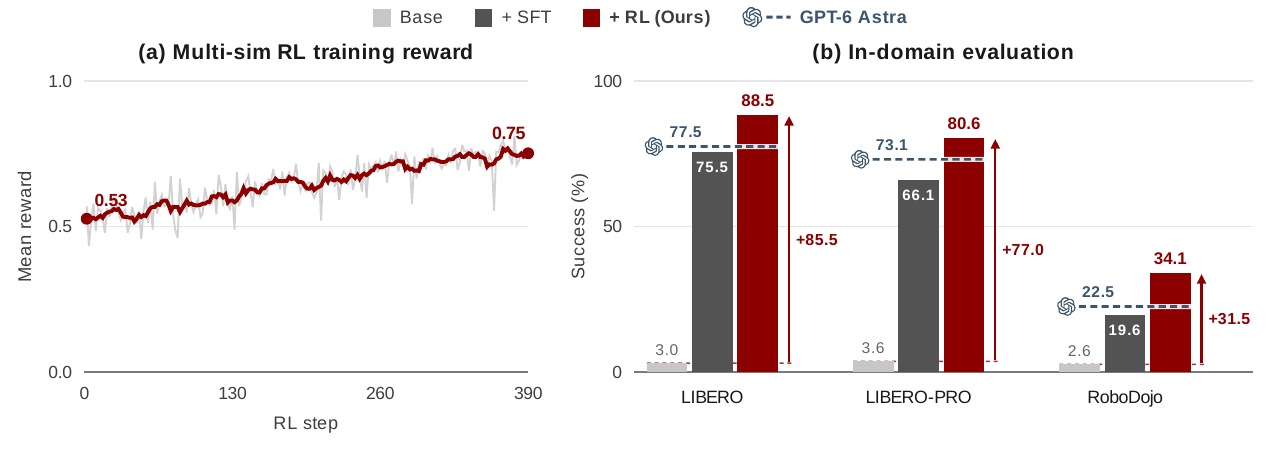}
  \caption{\textbf{Multi-simulation RL.}
    \emph{Left:} mean episode reward over LIBERO and RoboDojo per rollout (light) and smoothed (bold), over 390 optimizer steps.
    \emph{Right:} held-out in-domain success of the base model, after SFT and after RL (step~390). Dashed lines mark GPT-6 Astra controlling the end effector directly: our runs with PEAR's protocol at maximum effort on LIBERO and LIBERO-PRO, and the public leaderboard (medium effort, official protocol) on RoboDojo.}
  \label{fig:rl-training}
\end{figure}

\subsection{Stage 2: Multi-Simulation Reinforcement Learning}
\label{sec:post-rl}

From the Stage~1 SFT checkpoint, we run online multi-simulation RL jointly on all 40 LIBERO tasks and on the 21 RoboDojo tasks in the 5\%--85\% SFT success band.
Dropping near-zero tasks avoids rollouts that carry no signal under a sparse binary reward, and dropping saturated tasks keeps training on the tasks where within-group variance is highest.

Stopping is part of the task.
A benchmark's success check normally ends an episode the moment the scene is solved, so a policy trained against it never decides that it is done, yet a real robot has no such check.
We therefore hide it: the simulator never ends an episode on success or tells the policy so, and an episode ends when the policy calls \texttt{finish}, or one reply after its budget runs out.
The reward is binary: 1 when the policy calls \texttt{finish("success")} while the check holds, and 0 otherwise, including false claims, give-ups and episodes that never finish.
A rewarded episode is thus a claim the policy makes and the scene confirms. RL makes these claims more reliable: the share of \texttt{finish("success")} calls made while the scene is solved rises on all five benchmarks, from 66.2\% after SFT to 74.0\% on average.

We optimize the policy with GRPO~\cite{shao2024deepseekmath} plus Score Centering~\cite{marek2026scorecentering}, with no learned value critic and no KL penalty.
Rollouts come from a separate inference engine whose numerics differ slightly from the trainer's, and each batch of rollouts feeds two optimizer steps, so the sampling and training distributions differ. Score Centering subtracts from each token's score its expectation under the sampler's next-token distribution, which corrects the drift this mismatch adds to the policy gradient.
Over 390 optimizer steps, the balanced training reward rises steadily from 0.53 to 0.75 (Figure~\ref{fig:rl-training}, left).
On held-out in-domain layouts (Figure~\ref{fig:rl-training}, right), Stage~2 RL improves over SFT on LIBERO, counterfactual LIBERO-PRO, and the full 54-task RoboDojo suite.
PyRUA-Coder~1.0 reaches 88.5\% on LIBERO and 80.6\% on LIBERO-PRO; the frontier GPT-6 Astra, controlling the end effector directly at maximum reasoning effort, scores 77.5\% and 73.1\% in our runs with PEAR's protocol, and PEAR reports 80.6\% for it on LIBERO~\cite{tang2026pear}. At the same maximum effort in our full harness, GPT-6 Astra reaches 79.1\% on LIBERO-PRO with 4.2$\times$ fewer tokens (Table~\ref{tab:perception} uses \texttt{high} effort). On RoboDojo our policy scores 34.1\% on our 270-episode set; the public leaderboard lists 22.48\% for GPT-6 Astra at medium effort on its own 2,100-trial protocol~\cite{zhang2026unexpected}, so the two numbers are not from the same evaluation.

\section{Simulation Experiments and Analysis}
\label{sec:experiments}

We evaluate PyRUA-Coder~1.0 on five simulation benchmarks that span three physics engines (MuJoCo, Isaac~Sim, SAPIEN~3) and four robot embodiments (Table~\ref{tab:protocol}).
LIBERO, counterfactual LIBERO-PRO, and 54-task RoboDojo measure in-domain performance and robustness to perturbations, whereas RoboTwin~2.0 (Aloha-AgileX in SAPIEN~3) and RoboLab-120 (Panda with a Robotiq 2F-85 gripper and an angled shoulder camera) are never seen in SFT or RL.
For every method, an episode succeeds if the benchmark's success check holds at any step within its budget, as in PEAR's protocol.

\begin{table}[t!]
  \centering
  \caption{\textbf{Evaluation protocol for the five simulation benchmarks.} On RoboTwin~2.0, 5 of the 250 seeds fail RoboTwin's own expert feasibility check before evaluation and are excluded, leaving 245 valid episodes. Every method is scored over the full episode count listed, with any episode that fails to complete counted as a failure.}
  \label{tab:protocol}
  \scriptsize
  \setlength{\tabcolsep}{5pt}
  \begin{adjustbox}{max width=\linewidth}
  \begin{tabular}{@{}lllcllr@{}}
    \toprule
    \tbf{Benchmark} & \tbf{Simulator} & \tbf{Robot} & \tbf{Tasks} & \tbf{Setting} & \tbf{Per Task} & \tbf{Episodes} \\
    \midrule
    LIBERO & MuJoCo & Single-arm Franka Panda & 40 & In-domain & 5 held-out initial states & 200 \\
    LIBERO-PRO & MuJoCo & Single-arm Franka Panda & 160 & In-domain & 5 trials & 800 \\
    RoboDojo & Isaac Sim & Dual-arm ARX-X5 & 54 & In-domain & 5 unseen layouts & 270 \\
    RoboTwin~2.0 & SAPIEN~3 & Dual-arm Aloha-AgileX & 50 & Unseen robot and engine & 5 seeds & 245 \\
    RoboLab-120 & Isaac Sim & Single-arm Franka Panda, Robotiq 2F-85 & 120 & Unseen benchmark & 2 seeds & 240 \\
    \bottomrule
  \end{tabular}
  \end{adjustbox}
\end{table}

\subsection{Higher Success with 18\textendash 45$\times$ Fewer Tokens}
\label{sec:exp-main}

\begin{figure}[t!]
  \centering
  \includegraphics[width=\linewidth]{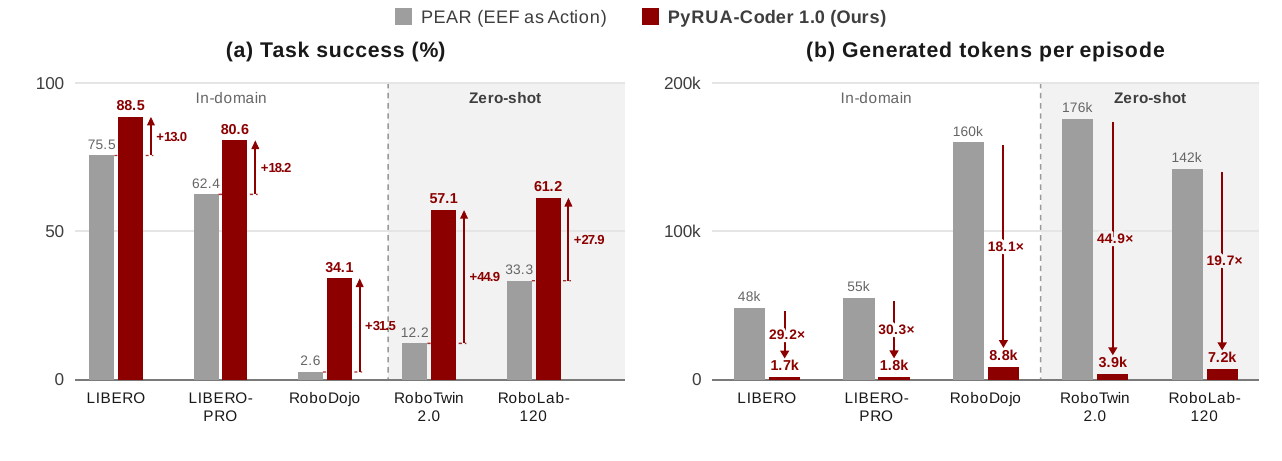}
  \caption{\textbf{Comparison with PEAR.} Success rate (left) and generated tokens per episode, reasoning included (right), on three in-domain and two zero-shot benchmarks. PEAR runs with its released model and its own protocol at its default reasoning effort; we ported the protocol to RoboTwin~2.0, which PEAR does not cover. PyRUA-Coder~1.0 succeeds more often on all five with 18--45$\times$ fewer tokens.}
  \label{fig:vs-pear}
\end{figure}

We first compare our policy with EEF as Action (Figure~\ref{fig:method}, \emph{(c)} against \emph{(a)}). Figure~\ref{fig:vs-pear} compares PyRUA-Coder~1.0 with PEAR~\cite{tang2026pear}, an open EEF-as-Action agent, which we run with its released model and its own observation-and-action protocol at the default \texttt{xhigh} reasoning effort (PEAR does not cover RoboTwin~2.0, so we ported the protocol there). PEAR's own paper reports 74.4\% on LIBERO, 3.9\% on RoboDojo and 37.3\% on RoboLab-120, on larger episode sets than ours (Table~\ref{tab:protocol}).

PyRUA-Coder~1.0 outperforms PEAR on every benchmark while cutting generated tokens per episode by 18--45$\times$.
On the single-arm suites, compact Python action chunking brings LIBERO to 88.5\% and counterfactual LIBERO-PRO to 80.6\%, with about 30$\times$ fewer tokens than PEAR.
The gap to PEAR is much wider on long-horizon bimanual and unseen benchmarks.
Because PEAR reasons at length before each waypoint, roughly two-thirds of its episodes on RoboDojo and RoboTwin~2.0 exhaust its 256k token limit without finishing.
PyRUA-Coder~1.0 completes these episodes in a few thousand tokens and leads PEAR by +31.5\,pt on 54-task RoboDojo, +44.9\,pt on zero-shot RoboTwin~2.0 (with 44.9$\times$ fewer tokens), and +27.9\,pt on zero-shot RoboLab-120.

\subsection{RCR Helps Zero-Shot Transfer}
\label{sec:exp-comments}

\begin{figure}[t!]
  \centering
  \includegraphics[width=\linewidth]{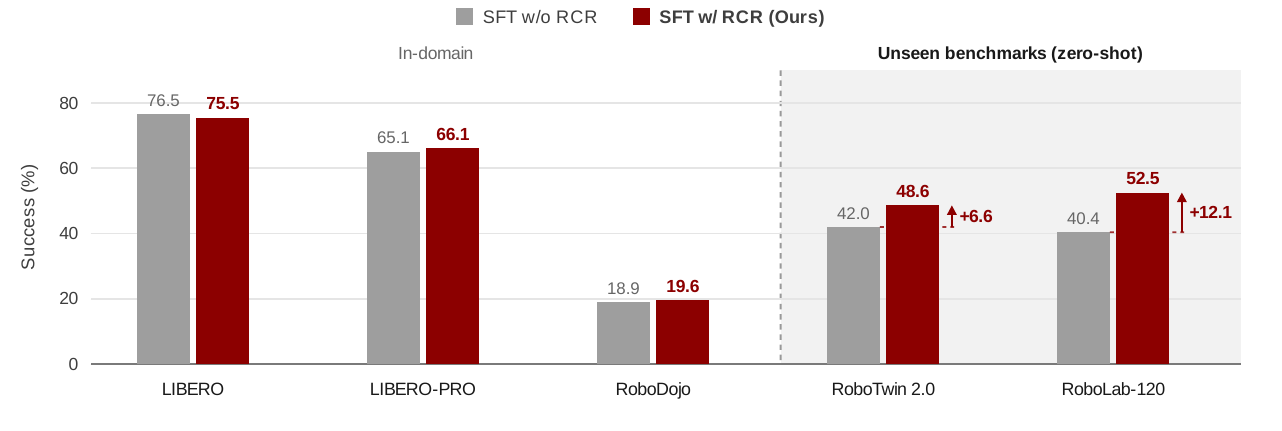}
  \caption{\textbf{Controlled SFT ablation of RCR across five benchmarks.} Both checkpoints train on the same 2,048 trajectories, with or without RCR. In domain the two differ by about one point, while RCR adds +6.6\,pt on unseen RoboTwin~2.0 and +12.1\,pt on unseen RoboLab-120.}
  \label{fig:comments-ablation}
\end{figure}

To find out why PyRUA-Coder~1.0 transfers well to unseen robots without long chains of thought, we remove RCR and keep the code. We train two SFT checkpoints with the same recipe on the same 2,048 teacher trajectories: one keeps the RCR annotations, and the other sees the same Python statements with the annotations removed before training, so it learns the code alone (Figure~\ref{fig:comments-ablation} and Table~\ref{tab:comments-ablation}).
On in-domain benchmarks, removing RCR changes the success rate by about one point.
On the two unseen benchmarks, however, RCR adds +6.6\,pt on RoboTwin~2.0 and +12.1\,pt on RoboLab-120.

Paired rollouts on the same unseen tasks and seeds show why.
Without RCR, once a motion misses or stalls on an unfamiliar gripper or geometry, the policy often repeats identical code cells until its step budget runs out, or declares success too early. These repetition loops occur in 35.8\% of RoboLab-120 episodes and 12.7\% of RoboTwin~2.0 episodes, against 3.3\% and 0.4\% with RCR.
The model with RCR also claims success less often when the task is not done: 69.9\% of its \texttt{finish("success")} calls are correct on RoboLab-120 and 56.1\% on RoboTwin~2.0, against 54.6\% and 43.0\% without it.
Here RCR serves as memory as well as reasoning: by keeping task-relevant context in view across turns, it helps the policy avoid repeating ineffective cells on grippers and objects it has never seen and adapt its next cell when a motion or a perception result fails.
Avoiding futile retries saves calls. On the unseen episodes that only the model with RCR solves, it uses 30--51\% fewer calls than the plain model spends on them; on episodes both solve it needs 10--25\% fewer calls, although its annotations make each reply 52--85\% longer, so it generates 13--66\% more tokens per episode.

\begin{table}[t!]
  \centering
  \caption{\textbf{RCR ablation and repetition loops.} Success rate on the five benchmarks, and the loop rate: the fraction of episodes on the two unseen benchmarks that get stuck repeating identical cells.}
  \label{tab:comments-ablation}
  \scriptsize
  \setlength{\tabcolsep}{4.2pt}
  \begin{adjustbox}{max width=\linewidth}
  \begin{tabular}{@{}lccc|cc|cc@{}}
    \toprule
    & \multicolumn{3}{c|}{\tbf{In-Domain}} & \multicolumn{2}{c|}{\tbf{Unseen Benchmarks}} & \multicolumn{2}{c}{\tbf{Loop Rate ($\downarrow$)}} \\
    \cmidrule(lr){2-4} \cmidrule(lr){5-6} \cmidrule(l){7-8}
    \tbf{SFT Variant} & LIBERO & LIBERO-PRO & RoboDojo & RoboTwin~2.0 & RoboLab-120 & RoboTwin & RoboLab \\
    \midrule
    w/o RCR & \tbf{76.5\%} & 65.1\% & 18.9\% & 42.0\% & 40.4\% & 12.7\% & 35.8\% \\
    \gain{\tbf{w/ RCR}} & \gain{75.5\%} & \gain{\tbf{66.1\%}} & \gain{\tbf{19.6\%}} & \gain{\tbf{48.6\%}} & \gain{\tbf{52.5\%}} & \gain{\tbf{0.4\%}} & \gain{\tbf{3.3\%}} \\
    \bottomrule
  \end{tabular}
  \end{adjustbox}
\end{table}

\subsection{Zero-Shot Transfer to Unseen Benchmarks}
\label{sec:exp-transfer}

\begin{figure}[t!]
  \centering
  \includegraphics[width=\linewidth]{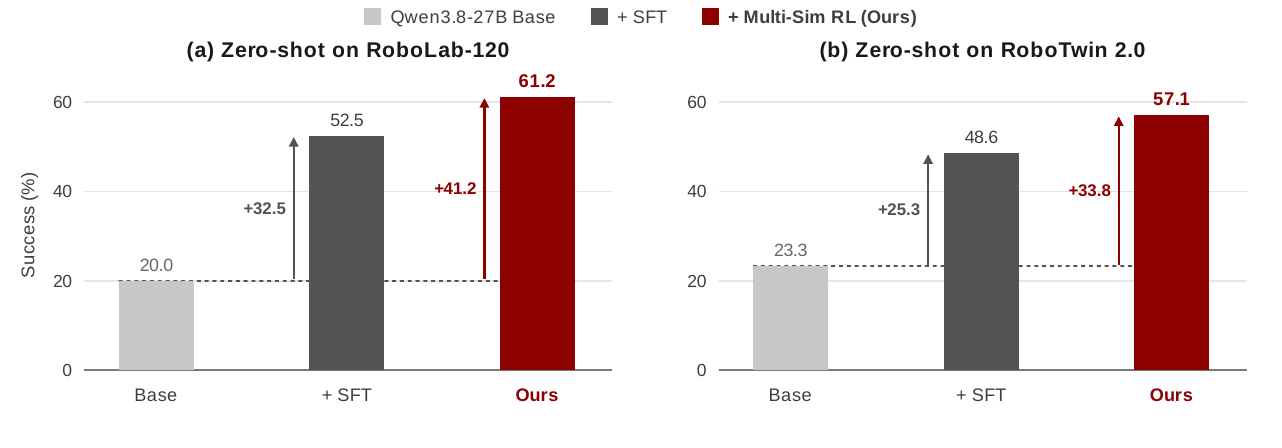}
  \caption{\textbf{Zero-shot transfer to unseen benchmarks.} Success of Qwen3.8-27B before post-training, after SFT and after RL (ours) on RoboLab-120 (left) and RoboTwin~2.0 (right), neither of which is used in training; all three run with extended thinking disabled, and arrows mark the gain over the base model.}
  \label{fig:zeroshot-transfer}
\end{figure}

Training uses only LIBERO (MuJoCo) and RoboDojo (Isaac~Sim), yet each post-training stage adds to zero-shot performance on unseen robots, grippers and camera angles, and on RoboTwin's unseen physics engine (Figure~\ref{fig:zeroshot-transfer}).
On RoboLab-120, which brings 120 unseen tasks, a new Robotiq 2F-85 gripper, and an angled shoulder viewpoint, success rises from 20.0\% for the base model to 52.5\% after SFT and 61.2\% after multi-simulation RL.
On RoboTwin~2.0, where both the SAPIEN~3 simulator and the Aloha-AgileX robot are unseen, success rises from 23.3\% to 48.6\% after SFT and 57.1\% after RL.
Post-training in two simulators thus builds programmatic control habits that transfer, rather than memorized simulator dynamics.

PyRUA-Coder~1.0 also generalizes much better than current vision-language-action (VLA) and world action models (WAMs).
Table~\ref{tab:vla-wam} compares them on RoboTwin~2.0's randomized setting, where no method has seen RoboTwin data.
Four of the nine VLAs and WAMs succeed in no episode, the best VLA reaches 4.0\%, and the best WAM, Dream-1~\cite{dreamlabs2026dream1}, reaches 15.0\%.
PyRUA-Coder~1.0 reaches 57.1\%, about 3.8 times the best of them, while PEAR, which reasons at length before every end-effector target, reaches 12.2\%.
Moving our policy to this robot takes only its Embodiment Card, because it computes end-effector targets in code from segmentation, depth and camera calibration, whereas VLAs and WAMs map images to motor commands learned on their training robots.

\begin{table}[t!]
  \centering
  \caption{\textbf{Zero-shot comparison with VLAs and WAMs on RoboTwin~2.0.} Success rate (\%) on the Aloha-AgileX robot in RoboTwin's randomized setting, over all 50 tasks, with no RoboTwin data or adaptation. VLA and WAM results are taken from Open-HumanWAM~\cite{ma2026openhumanwam} (50 episodes per task); PEAR and PyRUA-Coder~1.0 are evaluated under our protocol in Table~\ref{tab:protocol}.}
  \label{tab:vla-wam}
  \small
  \begin{tabular}{@{}llr@{}}
    \toprule
    \tbf{Method} & \tbf{Type} & \tbf{Success (\%)} \\
    \midrule
    InternVLA-A1.5~\cite{ma2026internvla} & VLA & 0.0 \\
    Hy-VLA-UMI~\cite{zhang2026hyvla} & VLA & 0.0 \\
    $\pi_0$~\cite{black2025pi0} & VLA & 0.1 \\
    $\pi_{0.5}$~\cite{intelligence2025pi05} & VLA & 1.2 \\
    Pelican-VLA~0.5~\cite{ding2026pelican} & VLA & 4.0 \\
    \midrule
    InternW0-$\Delta$~\cite{miao2026internw0} & WAM & 0.0 \\
    Zero-WAM~\cite{zhou2026zerowam} & WAM & 0.0 \\
    HumanWAM-Goal, robot data only~\cite{ma2026openhumanwam} & WAM & 11.6 \\
    HumanWAM-Goal, human and robot data~\cite{ma2026openhumanwam} & WAM & 14.2 \\
    Dream-1~\cite{dreamlabs2026dream1} & WAM & 15.0 \\
    \midrule
    PEAR~\cite{tang2026pear} & Robot-use agent & 12.2 \\
    \gain{\tbf{PyRUA-Coder~1.0 (ours)}} & \gain{\tbf{Robot-use agent}} & \gain{\tbf{57.1}} \\
    \bottomrule
  \end{tabular}
\end{table}

\Needspace{8\baselineskip}
\section{Real-World Deployment}
\label{sec:deployment}

\subsection{Real-Time Local Serving}
\label{sec:deploy-serving}

Writing robot control as short Python lowers latency on local workstation hardware in two ways.
First, a PyRUA-Coder~1.0 turn on LIBERO generates 154 tokens on average, against 2{,}850 for a PEAR turn that reasons in natural language before each target, so the full 27B policy can run locally on a single 48\,GB RTX~4090 GPU, alongside perception and stereo depth, without aggressive 4-bit weight quantization.

\begin{figure}[t!]
  \centering
  \includegraphics[width=\linewidth]{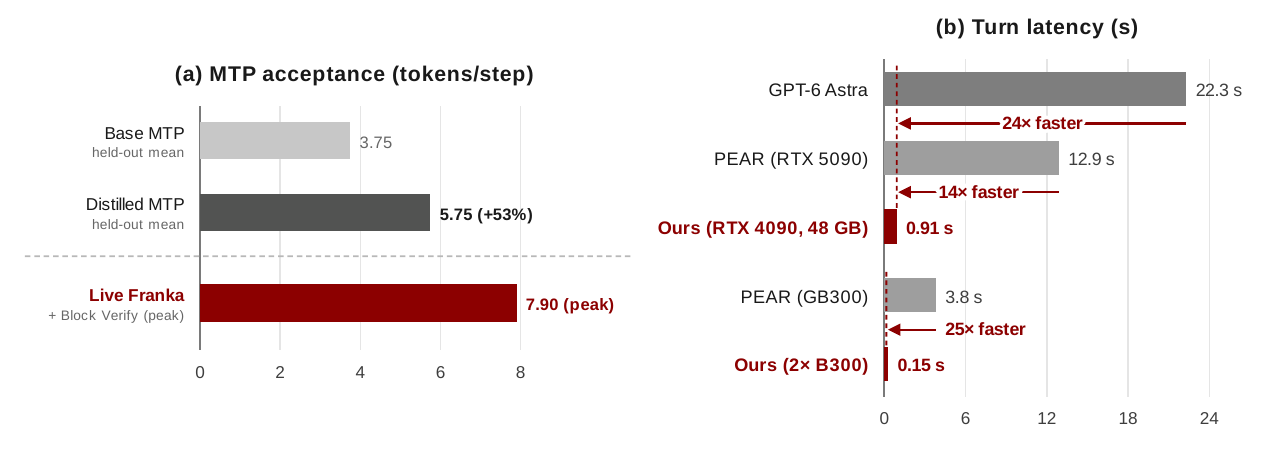}
  \caption{\textbf{Local serving speed.}
    \emph{Left:} accepted tokens per verification step: held-out mean under standard verification (without Block Verification), from 3.75 with the base MTP head to 5.75 after training on robot Python, separated by the dashed rule from peak 7.90 on live Franka runs with Block Verification.
    \emph{Right:} seconds per LIBERO turn on the GPU in each label (PEAR at its reported speeds); GPT-6 Astra is measured at max effort via its API on our robot.}
  \label{fig:latency}
\end{figure}

Second, code is easy to draft: multi-token-prediction drafts decode code faster than text (3.0$\times$ against 2.7$\times$)~\cite{gloeckle2024mtp}, and speculative decoding leaves the target model's outputs unchanged~\cite{leviathan2023speculative}.
Free-form natural-language reasoning varies widely in phrasing and word choice, which limits how many draft tokens a verifier can accept per step.
Robot Python, by contrast, has strict grammar, regular indentation, recurring \texttt{robo.*} API calls, and structured coordinate arrays, so its tokens are much easier to predict.
Distilling the model's native Multi-Token Prediction (MTP) draft head on PyRUA-Coder~1.0 trajectories raises held-out mean acceptance under standard verification (without Block Verification) from 3.75 to 5.75 tokens per step (+53\%); enabling lossless Block Verification~\cite{sun2025blockverif} on live Franka runs reaches up to 7.90 tokens per step at peak (Figure~\ref{fig:latency}, left).

To speed up inference without changing the model's outputs, we let ResearchBoost-Agent~\cite{dagroup2026researchboost} profile the serving stack of the full FP8 backbone; it keeps a change only if its frozen equivalence judge accepts it. The changes it kept are an L2-resident draft head, lossless Block Verification, and keeping the KV cache in its native BF16, none of which alters the model's output distribution.
A PyRUA-Coder~1.0 turn on LIBERO takes 0.91\,s on the RTX~4090 GPU shared with SAM~3 segmentation and ZED-M stereo depth (Figure~\ref{fig:teaser}(b) and Figure~\ref{fig:latency}, right), 14$\times$ faster than PEAR on an RTX~5090~\cite{tang2026pear} (12.9\,s) and 24$\times$ faster than GPT-6 Astra~\cite{openai2026astra}, which took 22.3\,s per turn at max effort through its API on our robot (123 turns). In the cloud, FlashRobo's serving recipe~\cite{yang2026flashrobo} (NVFP4 weights, a DFlash2 drafter and a two-GPU decode megakernel) brings a turn to 0.15\,s on two B300 GPUs, against 3.8\,s for PEAR on a GB300. Because each turn often chains multiple motion commands, the per-action speedup is larger still.

\subsection{Zero-Shot Transfer to an Unseen Dual-Arm Franka}
\label{sec:deploy-real}

With zero real-robot demonstrations and no training on this robot, we deploy the simulation-trained PyRUA-Coder~1.0 directly on an unseen physical dual-arm Franka Research~3 station with dual Robotiq 2F-85 grippers, an overhead ZED-M stereo camera, and dual wrist RealSense D405 RGB-D cameras, using the same unified harness and prompt prefix with only the Franka Embodiment Card swapped in.

\begin{figure}[t!]
  \centering
  \includegraphics[width=\linewidth]{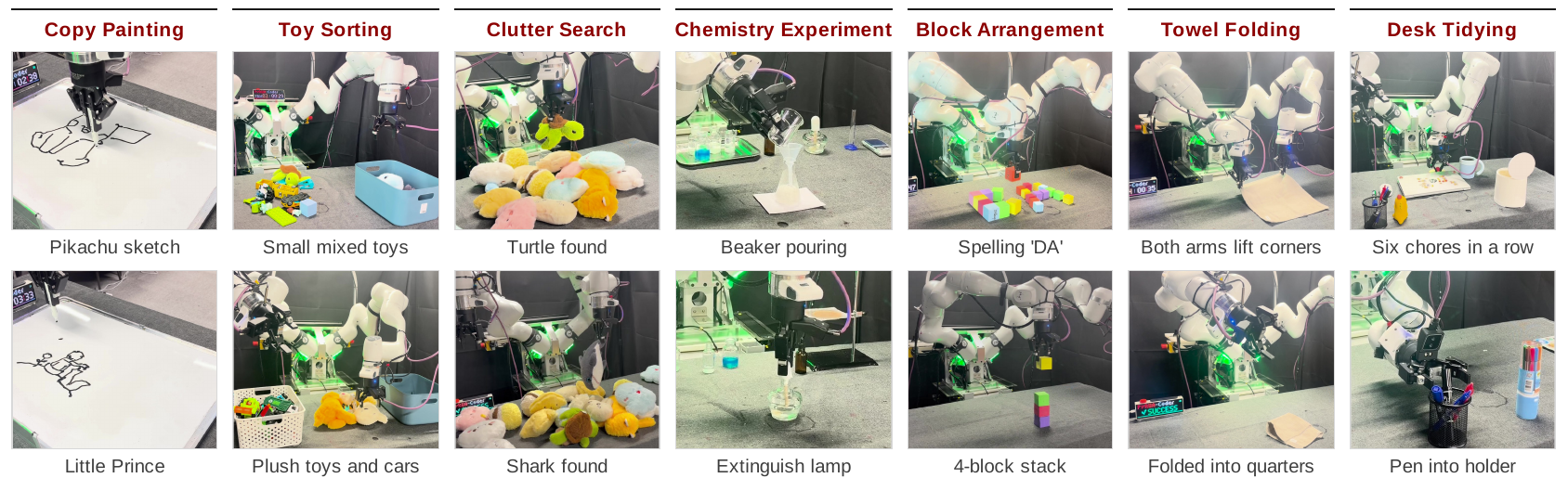}
  \caption{\textbf{Zero-shot real-world deployment on an unseen dual-arm Franka Research~3.} Keyframes from continuous, unedited runs in seven task families (Copy Painting, Toy Sorting, Clutter Search, Chemistry Experiment, Block Arrangement, Towel Folding and Desk Tidying), served locally on a single 48\,GB RTX~4090 GPU without real-robot training data.}
  \label{fig:real-gallery}
\end{figure}

\begin{table}[t!]
  \centering
  \caption{\textbf{Summary of the zero-shot real-world runs on the unseen dual-arm Franka Research~3.} All runs execute locally on a single 48\,GB RTX~4090 GPU using the simulation-trained PyRUA-Coder~1.0 27B policy, without real-robot training data. Real time is the mean over each family's runs.}
  \label{tab:real-summary}
  \footnotesize
  \setlength{\tabcolsep}{6pt}
  \begin{adjustbox}{max width=\linewidth}
  \begin{tabular}{@{}lllc@{}}
    \toprule
    \tbf{Task Family} & \tbf{Input} & \tbf{Representative Tasks} & \tbf{Avg.\ Real Time (s)} \\
    \midrule
    Copy Painting & Reference image & The Little Prince, Pikachu, Luffy, portrait, robot & 280.6 \\
    Toy Sorting & Language & Plush toys to blue basket, rigid toys to white basket & 368.3 \\
    Clutter Search & Target image & Find the pictured turtle or shark in a pile, setting others aside & 206.4 \\
    Chemistry Experiment & Language & Cap lit lamp, pour beaker to funnel, beaker on gauze, dropper & \phantom{0}57.0 \\
    Block Arrangement & Goal image & Finish ``DA'' layout, 4-block stack, 3-block re-stack & \phantom{0}81.6 \\
    Towel Folding & Language & Two-stage bimanual quarter fold of cloth towel & \phantom{0}89.0 \\
    Desk Tidying & Language & Pen upright in holder, stand marker tube, six chores in one instruction & 110.3 \\
    \bottomrule
  \end{tabular}
  \end{adjustbox}
\end{table}

Figure~\ref{fig:real-gallery} and Table~\ref{tab:real-summary} summarize continuous, unedited real-world runs across seven task families, all run locally in real time on a single 48\,GB RTX~4090 GPU.
Because the policy writes executable Python on top of the perception functions of its Robot API, one model handles different kinds of manipulation without task-specific engineering.
In Copy Painting, it extracts single-line strokes from a reference image in Python, maps the waypoints onto the whiteboard plane, calibrates marker contact by touch, and draws detailed figures such as \emph{The Little Prince} and \emph{Pikachu}.
In Toy Sorting, one natural-language instruction is enough for long-horizon semantic sorting of plush and rigid objects into separate baskets in cluttered scenes.
In Clutter Search, a picture names the target, a plush turtle in one run and a shark in another: the policy searches a pile of more than a dozen plush toys, setting the others aside with either arm until it can lift the pictured one out, in 27 and 29 model calls.
In Chemistry Experiment, the agent handles fragile glassware: it caps a lit alcohol lamp, pours a beaker cleanly into a glass funnel, sets a beaker on wire gauze, and transfers liquid with a dropper.
In Block Arrangement, a goal image specifies the arrangement, for tasks such as spelling ``DA'' and stacking blocks. The policy also notices and fixes its own errors: when a stacked block sits tilted, it zooms in, regrasps, rotates, and re-seats the block squarely before finishing.
In Towel Folding, the two arms work together to fold a deformable towel into quarters; Desk Tidying covers everyday cleanup, including inserting a pen upright into a mesh holder, righting a fallen marker tube, and completing six consecutive chores from one instruction in 30 model calls.

\Needspace{6\baselineskip}
\subsection{Repeated Trials}
\label{sec:deploy-repeat}

The runs above show what the policy can do; to measure how reliably it does so, we repeat two real-world tasks for ten consecutive trials each, filmed in one uncut take per task (Table~\ref{tab:real-trials}).

\paragraph{Protocol.}
Before each trial a person rebuilds the scene by hand, and every trial of a task uses the same instruction and runs without human help.
We judge each outcome from the video of the final state, not from the policy's report, and count trials that the operator stops or that end in an error as failures.

\begin{table}[b!]
  \centering
  \caption{\textbf{Repeated trials on the unseen dual-arm Franka Research~3.} Ten consecutive trials per task, filmed in one uncut take and judged from the video; real time is the mean over successful trials.}
  \label{tab:real-trials}
  \footnotesize
  \setlength{\tabcolsep}{6pt}
  \begin{tabular}{@{}lcc@{}}
    \toprule
    \tbf{Task} & \tbf{Success Rate} & \tbf{Avg.\ Real Time (s)} \\
    \midrule
    Goal-Image Stacking & 70\% (7/10) & \phantom{0}99.6 \\
    Clutter Search & 80\% (8/10) & 108.8 \\
    \bottomrule
  \end{tabular}
\end{table}

\begin{figure}[t!]
  \centering
  \includegraphics[width=\linewidth]{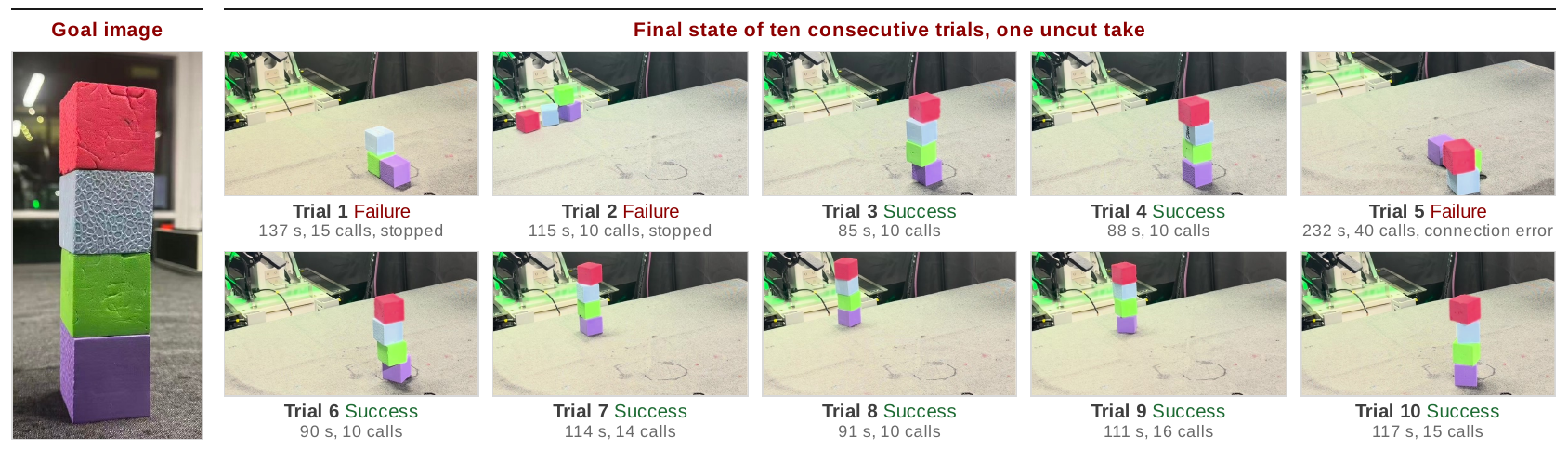}
  \caption{\textbf{Repeated goal-image stacking on the unseen dual-arm Franka.} Left: the goal photo given to the policy, taken in another room. Right: the final state of ten consecutive trials filmed in one uncut take, in order, with each trial's real time and number of model calls. Seven of the ten end with the four blocks stacked in the goal order. The operator stopped trials 1 and 2 after a partial tower fell or the blocks ended up side by side; trial 5 ended when the connection to the model server failed. The uncut video is on the project page.}
  \label{fig:stack-trials}
\end{figure}

\paragraph{Goal-Image Stacking.}
The policy receives a photo of a four-block tower taken in another room (purple, green, light blue and red from bottom to top) and the instruction ``Stack the blocks on the table in the order shown in the picture''; before each trial a person places the four blocks apart on the table.
A trial succeeds if the four blocks stand in the goal order when the run ends (Figure~\ref{fig:stack-trials}).
PyRUA-Coder~1.0 succeeds in 7 of the 10 trials.
A successful trial takes 99.6\,s and 12.1 model calls on average (85--117\,s, 10--16 calls).
Of the three failures, the operator stopped two, after a partial tower toppled or the blocks ended up side by side; the third ended after 40 model calls, when the connection to the local model server failed while the policy was rebuilding a three-block tower that had fallen twice.
The policy never reported success on a failed trial: in all 7 trials where it called \texttt{finish}, the tower matched the goal.

\begin{figure}[t!]
  \centering
  \includegraphics[width=\linewidth]{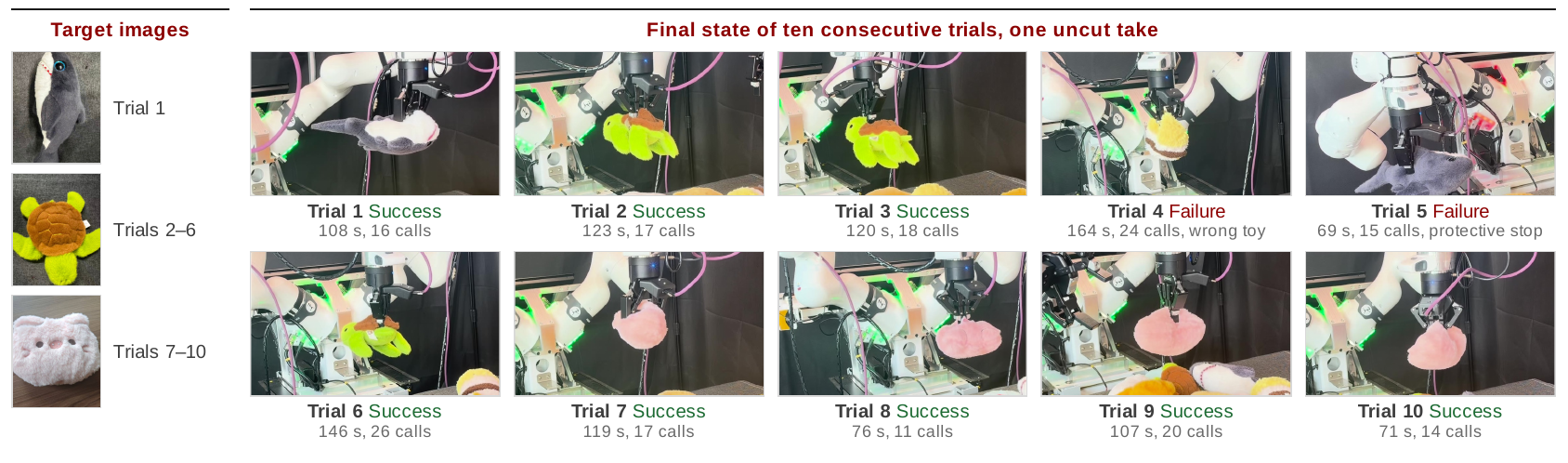}
  \caption{\textbf{Repeated clutter search on the unseen dual-arm Franka.} Left: the target photos given to the policy, taken elsewhere. Right: the final state of ten consecutive trials filmed in one uncut take, in order, with each trial's real time and number of model calls. In eight of the ten the policy holds the pictured toy. In trial 4 it called \texttt{finish} holding a burger-shaped toy it took for the turtle; trial 5 ended when the controller stopped the right arm for a self-collision. The uncut video is on the project page.}
  \label{fig:search-trials}
\end{figure}

\paragraph{Clutter Search.}
About ten plush toys lie in a pile on the table, fewer than in the runs above.
The policy receives a photo of one of them, taken elsewhere, and the instruction to find that toy in the pile and grab it, setting aside with either arm the toys that cover it.
Before each trial a person piles the toys again, and the target starts fully or mostly hidden; it is a shark in trial 1, a turtle in trials 2--6 and a pink round-face toy in trials 7--10 (Figure~\ref{fig:search-trials}).
A trial succeeds if the policy holds the pictured toy above the table when the run ends.
PyRUA-Coder~1.0 succeeds in 8 of the 10 trials.
A successful trial takes 108.8\,s and 17.4 model calls on average (71--146\,s, 11--26 calls).
In trial 5 the robot controller halted the right arm with a self-collision protective stop as the arm withdrew after setting a toy aside; this fault needs an operator to clear it, and the run ended in an error after 15 model calls.
Trial 4 holds the only false report in the two tasks: with the turtle still buried, the policy grasped a burger-shaped toy, took its brown band and yellow top for the turtle lying upside down, and called \texttt{finish}.

\FloatBarrier
\section{Related Work}
\label{sec:related}

\paragraph{Vision-Language-Action and World Action Policies.}
VLA models such as RT-2~\cite{brohan2023rt2}, OpenVLA~\cite{kim2024openvla}, $\pi_0$~\cite{black2025pi0}, $\pi_{0.5}$~\cite{intelligence2025pi05} and Gemini Robotics~\cite{gemini2025robotics} fine-tune VLMs on teleoperated demonstrations to output low-level actions; world action models such as Cosmos~3~\cite{nvidia2026cosmos3}, VPP~2~\cite{guo2026vpp2}, InternW0-$\Delta$~\cite{miao2026internw0} and zero-shot world action policies~\cite{ye2026wam} add video dynamics prediction, and ViGAR~\cite{gong2026vigar} extends them with visual subgoal planning for compositional and in-context manipulation.
They do well in domain, for example on LIBERO~\cite{liu2023libero}, but degrade under counterfactual layouts or instructions~\cite{zhou2025liberopro,fei2026liberoplus} and need embodiment-specific demonstrations to move across robots, cameras and physics engines~\cite{chen2026robodojo,chen2025robotwin2,yang2026robolab}.
PyRUA-Coder~1.0 instead acts through a cross-embodiment end-effector interface and is trained only in simulation, without real-robot demonstrations.

\paragraph{Robot-Use Agents.}
Language-conditioned planners first grounded high-level skills through affordances or feedback~\cite{ahn2022saycan,huang2022inner}, and Code as Policies~\cite{liang2023code}, ProgPrompt~\cite{singh2023progprompt} and VoxPoser~\cite{huang2023voxposer} showed that generated programs can compose skills, task logic and spatial constraints.
The Robot API of PyRUA-Coder~1.0 has no scripted skills: it exposes end-effector targets, the gripper, cameras and perception, and the policy reads each cell's printed results and new images before writing the next.
Building on code actions in language-model agents~\cite{wang2024codeact}, recent robot-use agents give a VLM an interactive perception and motion interface. Some write code, as in CaP-X~\cite{fu2026capx}, ASPIRE~\cite{lu2026aspire}, VLCP~\cite{naouali2026vlcp} and PhysicalRSI~1.0~\cite{physicalrsi2026}; others call structured primitives, as in Harness~VLA~\cite{zhang2026harness} and Show-Harness~\cite{chen2026showharness}, or terminal commands, as in OpenRUA~\cite{chu2026openrua}. uni-robot-agent~\cite{yuan2026unirobotagent} builds such a harness for open-weight models, and frontier-model probes run GPT-6 Astra directly as an end-effector policy~\cite{yang2026astranomy,zhang2026unexpected}.
In the PyRUA family, PyRUA-Lean~\cite{si2026pyrualean} showed that interactive Python beats single-call tool use at far lower token cost; PyRUA-REAL~\cite{wang2026pyruareal} and PyRUA-Dex~\cite{ruan2026pyruadex} use frontier cloud agents for real-world self-improvement and dexterous policies, and in PyRUA-DataFarm~\cite{zhang2026datafarm} a coding agent takes the teleoperator's place, rebuilding a task in simulation from one calibration episode while a video model renders the rollouts as photographic training data.
PyRUA-Coder~1.0 takes PyRUA-Lean's harness to five platforms under one prompt and swaps its cloud models for an open 27B model running locally in real time.

\paragraph{Post-Training for Computer and Robot Use.}
Open multimodal models have been post-trained into computer-use agents through demonstration SFT with synthesized reflective thoughts~\cite{wang2025opencua}, verifiable environments~\cite{wang2026cuagym}, native GUI agents~\cite{qin2025uitars,lu2026qwencua} and online RL~\cite{bai2024digirl,qi2025webrl}, building on verifiable-reward RL such as GRPO~\cite{shao2024deepseekmath,guo2025deepseekr1} and DAPO~\cite{yu2025dapo}, off-policy corrections such as Score Centering~\cite{marek2026scorecentering}, and studies of when SFT generalizes~\cite{chu2025sftmemorizes,ren2026rethinking,karan2026sampling}.
For robot use, PEAR~\cite{tang2026pear} post-trains Qwen3.8-27B in simulation as an EEF-as-Action agent that reasons for thousands of tokens before each pose, CaPtain~\cite{fan2026captain} trains a code-emitting agent with an online simulator-state critic in one simulator, AgenticRoboRL~\cite{liu2026agenticroborl} trains planners that mainly call a frozen VLA, and ORA~\cite{yang2026ora} is a zero-shot tool-calling harness for an open-weight model.
PyRUA-Coder~1.0 trains jointly in two simulators from a binary success reward and replaces standalone reasoning with Residual Contextual Reasoning, which preserves only the task-relevant context its code does not express, helping zero-shot transfer with 18--45$\times$ fewer tokens than PEAR.
The name follows residual learning~\cite{he2016resnet}; unlike residual policies that learn a correction to a base controller's actions~\cite{silver2018residual,johannink2019residual}, RCR consists of line-level semantic annotations within the policy's own code, and the actions come entirely from that code.

\Needspace{8\baselineskip}
\section{Conclusion, Limitations, and Future Directions}
\label{sec:conclusion}

We presented PyRUA-Coder~1.0, a step towards a real-time open-world robot-use agent: an open 27B model, trained entirely in simulation, that acts in code with Residual Contextual Reasoning and runs zero-shot on physical robots in real time.
We designed its parts together: a unified robot-use harness built on PyRUA-Lean, Residual Context Distillation, in which the model learns to write RCR on its own, binary-reward multi-simulation RL with GRPO and Score Centering, and self-trained MTP speculative decoding with FP8 serving that ResearchBoost-Agent sped up without changing the model's outputs. Together they give PyRUA-Coder~1.0 large gains in manipulation accuracy, token efficiency, and local execution speed at the same time.
On all five simulation benchmarks, PyRUA-Coder~1.0 outperforms PEAR while generating 18--45$\times$ fewer tokens per episode. It transfers zero-shot to the unseen benchmarks, robots and grippers of RoboTwin~2.0 and RoboLab-120, where RCR adds 6.6 and 12.1 points over code alone, and its 57.1\% on RoboTwin~2.0 is 3.8$\times$ the strongest evaluated VLA or world action model. It also runs directly on an unseen physical dual-arm Franka Research~3 at $\sim$1\,s per turn, locally on a single 48\,GB RTX~4090 GPU, with zero real-robot demonstrations.
Our findings suggest that effective open-world robot use requires not more explicit reasoning but a more expressive action representation complemented by task-relevant residual context: code captures spatial relationships, temporal dependencies and compositional logic over a cross-embodiment Robot API, RCR adds the task-relevant context the code does not express and aids zero-shot transfer without long chains of thought, and regular syntax speeds up speculative decoding.

Several limitations and open robustness questions remain.
First, because of limited compute, PyRUA-Coder~1.0 starts from a compact 27B backbone (Qwen3.8-27B), uses a modest SFT cold-start corpus, and runs RL in only two simulators without real-robot training data.
Its benchmark gains over existing open robot-use agents are large, but it is still clearly behind frontier proprietary models on complex, long-horizon bimanual geometry and fine physical edge cases.
Second, a 27B model has limited capacity to resolve ambiguous goals, so its reliability on complex multi-stage tasks, including several of our real-world demonstrations, can depend strongly on how clearly the prompt spells out task semantics and physical constraints.
Third, training uses a simple 1:1 split between LIBERO and RoboDojo, and we have not systematically studied multi-simulator data mixtures across morphologies, physics engines, or task difficulty. As the perception ablation (\Cref{sec:harness-ablation}) shows, a compact 27B policy also depends heavily on its perception modules, whose failure boundaries under heavy occlusion, reflective glassware, or calibration drift we have not yet fully stress-tested.

With PyRUA-Coder~1.0 as a starting point, we see several directions for future work.
First, we expect further gains in embodied capability to depend on scaling foundation model capacity, trajectory synthesis, and multi-simulator RL together, including systematic data-mixture schedules and broader coverage of robot morphologies, articulated environments, and contact-rich manipulation tasks.
Second, we plan to pursue \emph{model--harness co-design}, developing the policy and its harness together so that stronger models can gradually rely less on explicit perception while keeping programmatic precision, verifiable guards, and low-latency local serving.
Third, we aim to cut local inference latency further and to add lightweight real-world interaction and failure-recovery experience, to improve robustness to underspecified instructions and unconstrained physical scenes.
By improving capability and real-time local efficiency together, we hope PyRUA-Coder helps make generalizable physical intelligence practical on real robots.

\clearpage
\bibliographystyle{plainnat}
\setlength{\bibhang}{0pt}
\setlength\bibindent{0pt}
\bibliography{references}

\end{document}